\documentclass[10pt,twocolumn,letterpaper]{article}

\usepackage[pagenumbers]{cvpr}      % To produce the REVIEW version
\usepackage[T1]{fontenc}
\makeatletter
\newcommand{\runinheadingfont}{\normalfont\normalsize\bfseries\spaceskip=\fontdimen2\font\relax\xspaceskip=\spaceskip}
\AtBeginDocument{\leftskip=0pt\relax\rightskip=0pt\relax\parfillskip=0pt plus 1fil\relax}
\renewcommand{\subsection}{\@startsection{subsection}{2}{\z@}{1.0ex plus .3ex minus .2ex}{-0.65em}{\runinheadingfont}}
\renewcommand{\subsubsection}{\@startsection{subsubsection}{3}{\z@}{1.0ex plus .3ex minus .2ex}{-0.65em}{\runinheadingfont}}
\renewcommand{\paragraph}{\@startsection{paragraph}{4}{\z@}{1.0ex plus .3ex minus .2ex}{-0.65em}{\runinheadingfont}}
\newcommand{\sarheadingstyle}{%
  \setcounter{secnumdepth}{2}%
  \renewcommand{\subsection}{\@ifstar\cvprssubsect\cvprsubsect}%
}
\makeatother

\definecolor{cvprblue}{rgb}{0.21,0.49,0.74}
\usepackage[pagebackref,breaklinks,colorlinks,allcolors=cvprblue]{hyperref}

\def\confName{CVPR}
\def\confYear{2027}

\title{PathoAlign: Pathology-Adapted Dense Correspondence for Gigapixel Whole-Slide Image Registration}

\author{%
\begin{minipage}{0.98\textwidth}
\centering
Yi Wang$^{1,*}$ \quad Jiamin Yang$^{2}$ \quad Xiaoyu Tang$^{3}$ \quad
Pengwei Liu$^{4}$ \quad Ren Sun$^{1,*}$\\[6pt]
\small
$^{1}$Center for Infectious Disease Research, School of Medicine, Westlake University,\\
Hangzhou, Zhejiang Province 310024, China\\[3pt]
$^{2}$Dahua Technology Co., Ltd., No. 1199 Binan Street, Binjiang District,\\
Hangzhou, Zhejiang Province 310051, China\\[3pt]
$^{3}$Zhongshan Ophthalmic Center, Sun Yat-Sen University, WHO Collaborating Centre for Eye Care and Vision,\\
State Key Laboratory of Ophthalmology, Guangdong Provincial Key Laboratory of Ophthalmology and Visual Science,\\
Guangdong Provincial Clinical Research Center for Ocular Diseases, Guangzhou 510060, China\\[3pt]
$^{4}$College of Control Science and Engineering, Zhejiang University,\\
Hangzhou, Zhejiang Province 310027, China\\[5pt]
\footnotesize
Yi Wang: \href{mailto:wangyi32@westlake.edu.cn}{\nolinkurl{wangyi32@westlake.edu.cn}};
Jiamin Yang: \href{mailto:yangjiamin@zju.edu.cn}{\nolinkurl{yangjiamin@zju.edu.cn}}\\
Xiaoyu Tang: \href{mailto:Xiao-yu_Tang@outlook.com}{\nolinkurl{Xiao-yu_Tang@outlook.com}};
Pengwei Liu: \href{mailto:liupw@zju.edu.cn}{\nolinkurl{liupw@zju.edu.cn}}\\
Ren Sun: \href{mailto:sunren@westlake.edu.cn}{\nolinkurl{sunren@westlake.edu.cn}}\\[3pt]
$^{*}$Corresponding authors: Yi Wang and Ren Sun.
\end{minipage}}
\hypersetup{pdfauthor={Yi Wang, Jiamin Yang, Xiaoyu Tang, Pengwei Liu, Ren Sun}}

\begin{document}
\maketitle

\begin{abstract}
Whole-slide image (WSI) registration is fundamental to integrating spatial information across tissue sections, enabling quantitative biological and medical studies of tissue organization, disease processes, and three-dimensional anatomy.
Existing WSI registration methods are predominantly landmark- or anchor-based and rely on sparse correspondences or isolated local regions.
Such representations provide insufficient spatial constraints for complex local alignment because gigapixel WSIs contain substantially denser structures over a wider range of scales than ordinary images.
Additionally, in existing dense matching methods, coarse errors constrain subsequent local refinement, and the best resolution varies across WSI pairs.
We present PathoAlign, the first pathology-adapted dense feature matching-based WSI registration model.
PathoAlign combines large-scale synthetic WSI training, quality-aware supervision, and multi-resolution correspondence fusion during inference to achieve robust global matching and accurate local refinement under cross-stain appearance variation, nonlinear deformation, and partial tissue loss.
Extensive experiments on multiple public benchmarks and a new expert-annotated serial-section mouse retinal dataset for three-dimensional reconstruction demonstrate state-of-the-art performance, particularly in challenging registration scenarios.
\end{abstract}

\begin{figure}[!t]
    \centering
    % Replace only the bottom-right label without resampling the source image.
    \begin{minipage}{0.90\linewidth}
    \begingroup
    \setlength{\unitlength}{\linewidth}
    \begin{picture}(1,1.360632)
        \put(0,0){\includegraphics[width=\linewidth]{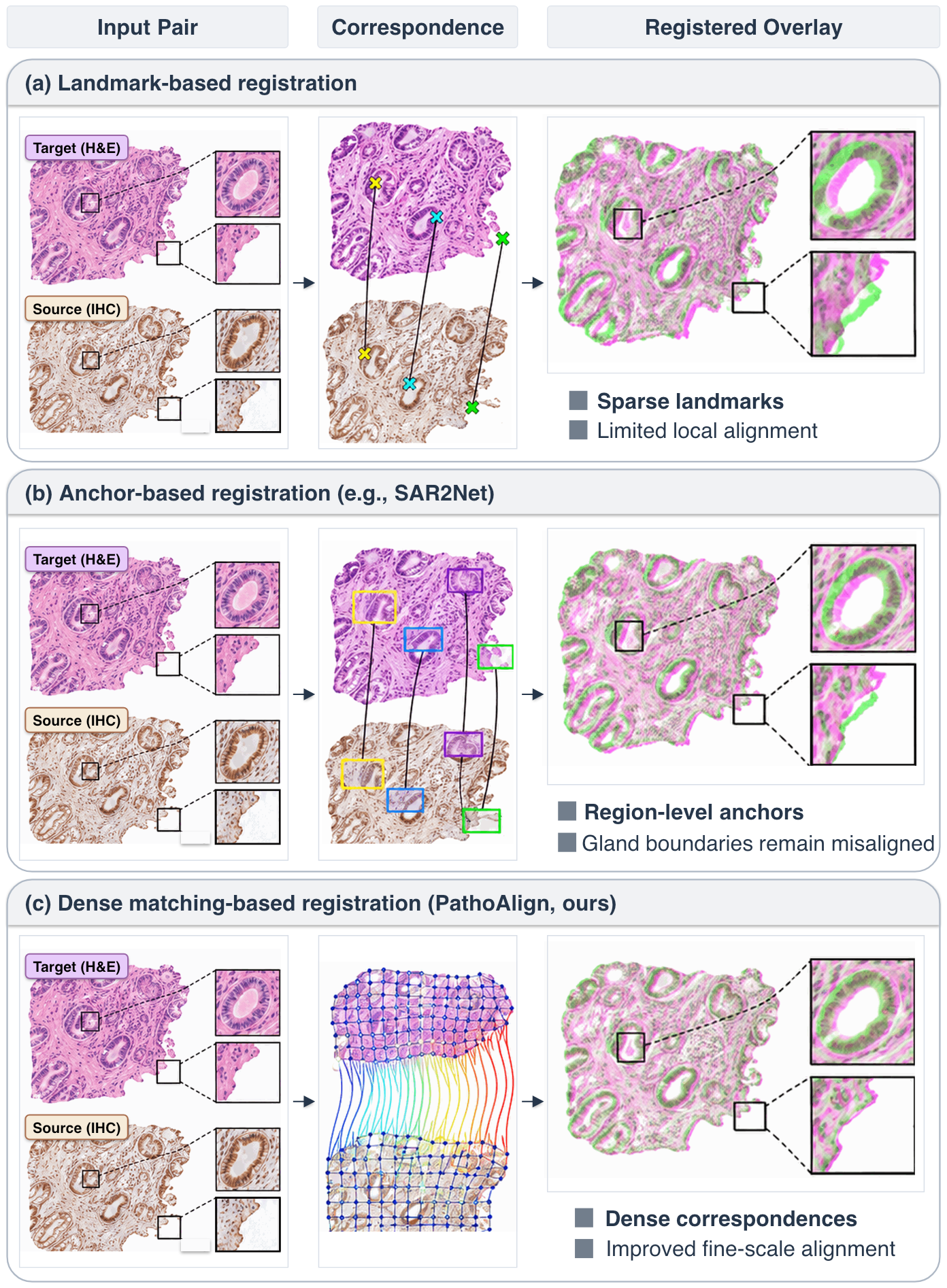}}
        \put(0.632,0.057){\color{white}\rule{0.340\linewidth}{0.030\linewidth}}
        \put(0.639,0.065){\makebox(0,0)[lb]{\fontsize{0.0225\linewidth}{0.026\linewidth}\selectfont\sffamily\bfseries\color[RGB]{39,55,73}Pixel-wise correspondences}}
    \end{picture}
    \endgroup
    \end{minipage}
    \caption{Correspondence paradigms for WSI registration. PathoAlign uses dense tissue correspondences to constrain fine-scale alignment beyond sparse landmarks or region anchors.}
    \label{fig:correspondence_paradigms}
\end{figure}
\begin{figure*}[!t]
    \centering
    \begingroup
    \setlength{\unitlength}{\textwidth}
    \begin{picture}(1,0.477318)
        \put(0,0){\includegraphics[width=\textwidth]{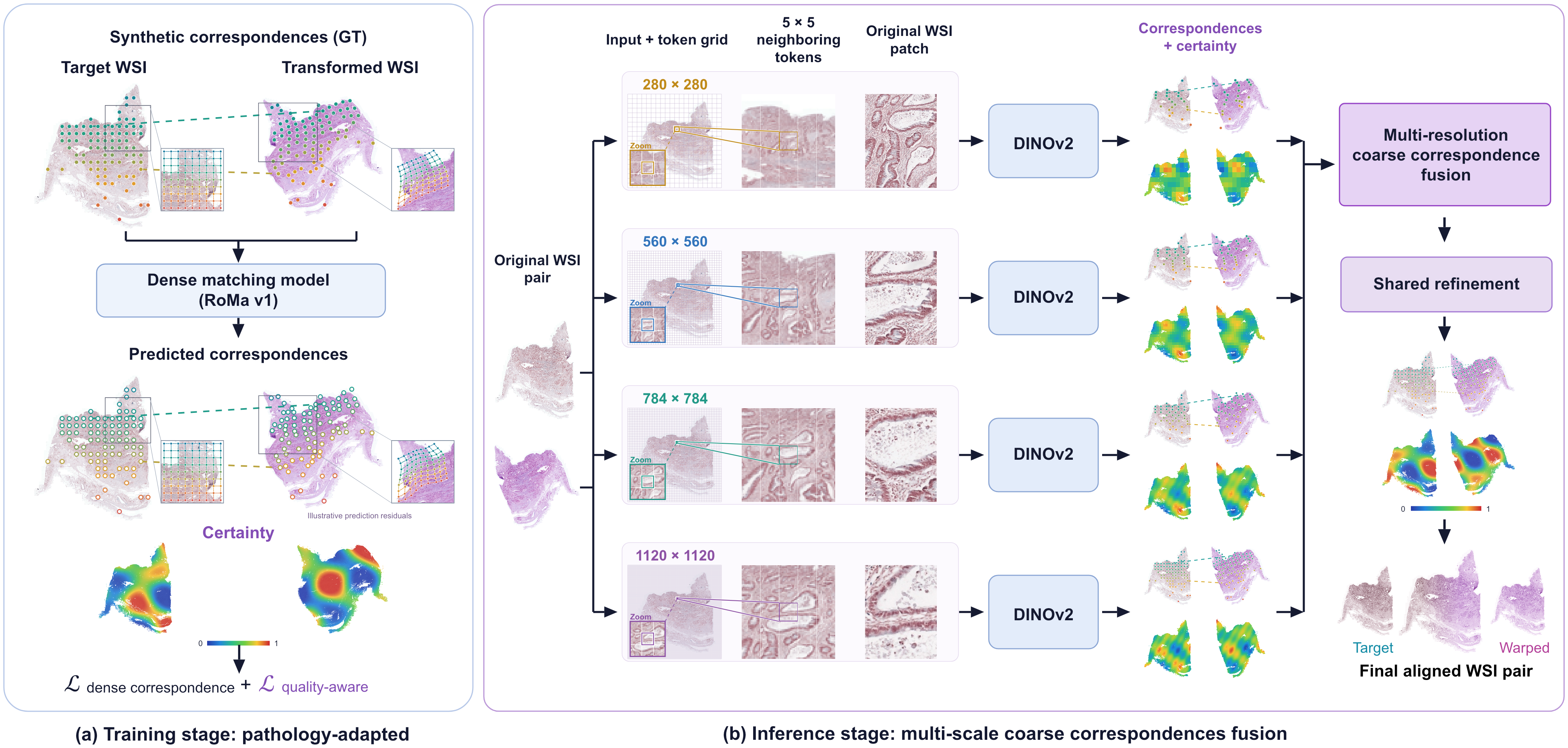}}
        \put(0.31,0){\color{white}\rule{0.69\textwidth}{0.019\textwidth}}
        \put(0.46,0.004){\makebox(0,0)[lb]{\fontsize{0.0108\textwidth}{0.013\textwidth}\selectfont\sffamily\bfseries\color[RGB]{24,29,51}(b) Inference stage: multi-resolution coarse correspondences fusion}}
    \end{picture}
    \endgroup
    \caption{PathoAlign adapts dense matching to pathology and fuses multi-resolution coarse correspondences for WSI registration. (a) Synthetic pathology pairs provide dense geometric supervision and localization-quality-aware certainty targets. (b) At inference, a shared encoder and matching decoder predict correspondences at four resolutions. Reliability-guided fusion combines these predictions before shared local refinement and WSI warping.}
    \label{fig:pipeline}
\end{figure*}    
\section{Introduction}
\label{sec:intro}

Whole-slide image (WSI) registration establishes spatial correspondence across serial sections and staining protocols, supporting annotation transfer, spatial biomarker analysis, and three-dimensional tissue reconstruction~\cite{gatenbee2023valis,lotz2023hyreco}. Appearance variation, nonlinear deformation, missing tissue, and section-specific structures make this task challenging~\cite{borovec2020anhir,lotz2023hyreco}. Gigapixel pathology also requires reasoning across tissue scales: global organization disambiguates repetitive morphology, while glands, cell clusters, and nuclei provide local alignment evidence. Downsampling can erase these details, whereas isolated high-resolution regions lack global context.

Classical registration optimizes image similarity under regularized deformation models~\cite{rueckert1999ffd,thirion1998demons,beg2005lddmm,avants2008syn}. Practical systems such as VALIS and RegWSI combine landmark-based initialization with nonrigid refinement~\cite{gatenbee2023valis,wodzinski2024regwsi}, while SAR2Net learns anchor-conditioned representations for region retrieval and alignment~\cite{shen2026sar2net}. As illustrated in Fig.~\ref{fig:correspondence_paradigms}, localized landmark or anchor constraints may be insufficient for fine-scale alignment throughout a WSI. Interpolating these constraints into a dense deformation does not supply additional correspondence evidence.

Dense matchers instead estimate pixel-wise correspondences~\cite{edstedt2023dkm,edstedt2024roma}. RoMa combines global coarse matching with local refinement, providing both context and fine-grained precision~\cite{edstedt2024roma}. However, transferring natural-image matching to WSIs introduces a domain gap in appearance and repetitive morphology. It also compresses hundreds of millions to billions of pixels into a standard coarse input of only $560\times560$ pixels. A single coarse view may therefore obscure important tissue structures, and subsequent local refinement cannot reliably correct large coarse-matching errors.

We present PathoAlign, a pathology-adapted dense matching framework for WSI registration. Large-scale synthetic pathology pairs and localization-quality-aware supervision adapt correspondence prediction and certainty estimation to histology. At inference, multi-resolution coarse correspondence fusion integrates dense mappings and certainty estimates from several full-field input resolutions, rather than aggregating feature representations across scales. Predicted certainty and forward--backward consistency gate alternative correspondences before shared local refinement. This design incorporates evidence at different tissue scales while retaining bounded-resolution computation and requiring no ground-truth landmarks during inference.

Our contributions are threefold. First, we adapt dense matching to histopathology through synthetic WSI training and quality-aware supervision. Second, we introduce inference-time multi-resolution coarse correspondence fusion to improve the reliability of the field supplied to local refinement. Third, we evaluate PathoAlign on ANHIR~\cite{borovec2020anhir}, HyReCo~\cite{lotz2023hyreco}, and an in-house expert-annotated benchmark of serial H\&E-stained mouse retinal sections. These benchmarks cover heterogeneous stains, adjacent sections, and incomplete tissue correspondence. PathoAlign achieves lower registration errors than the evaluated competing methods across all three datasets.

\section{Related Work}
\label{sec:related_work}

\subsection{Histological WSI Registration.}

WSI registration typically combines global initialization with local deformation estimation. Patch-based approaches~\cite{lotz2016patch}, VALIS~\cite{gatenbee2023valis}, and DeeperHistReg~\cite{wodzinski2024deeperhistreg} address slide-scale alignment. DFBR estimates global transformations from deep features~\cite{awan2023deepfeature}, while MSGM and RegWSI use descriptor- or keypoint-based initialization~\cite{li2024msgm,wodzinski2024regwsi}. CGNReg predicts displacement fields after stain translation~\cite{roy2023cgnreg}, CORE combines feature matches with nuclei registration~\cite{nasir2025core}, and SAR2Net learns anchor-conditioned region representations~\cite{shen2026sar2net}. Unlike these localized matching or displacement-estimation strategies, PathoAlign establishes dense tissue correspondences before local refinement.

\subsection{Dense Correspondence Learning.}

Sparse pipelines combine keypoint detectors such as SIFT and SuperPoint~\cite{lowe2004sift,detone2018superpoint} with matchers such as SuperGlue and LightGlue~\cite{sarlin2020superglue,lindenberger2023lightglue}. Detector-free approaches, including LoFTR, MatchFormer, Efficient LoFTR, and ASpanFormer, improve contextual matching without a separate detector~\cite{sun2021loftr,wang2022matchformer,wang2024efficientloftr,chen2022aspanformer}, but do not necessarily produce fully dense mappings. DKM learns dense correspondences through kernelized matching~\cite{edstedt2023dkm}, and RoMa combines pretrained features with local refinement~\cite{edstedt2024roma}. RAPID already applies RoMa to WSI reconstruction~\cite{schouten2026rapid}. Our contribution is pathology adaptation and multi-resolution correspondence fusion, rather than the first use of RoMa in pathology.

\subsection{Multi-Scale Matching and Reliability.}

GLU-Net combines global and local correlation~\cite{truong2020glunet}, while PDC-Net estimates flow uncertainty~\cite{truong2021pdcnet}. CGNReg and MSGM exploit multiple scales in pathology~\cite{roy2023cgnreg,li2024msgm}. In general-purpose matching, RoMa v2 improves resolution robustness through mixed-resolution training, resolution-aware positional encoding, and hierarchical refinement~\cite{edstedt2026romav2}. Unlike these designs, PathoAlign fuses coarse correspondence predictions from multiple full-field WSI resolutions at inference, using certainty and forward--backward consistency before shared refinement.

\sarheadingstyle
\section{Methods}
\label{sec:method}

\subsection{Model Architecture}
\label{sec:method_overview}

% Allow the opening equation to move to the next column independently of the headings.
\begingroup
\predisplaypenalty=0
Let $A:\Omega_A\rightarrow\mathbb{R}^3$ be a fixed WSI and $B:\Omega_B\rightarrow\mathbb{R}^3$ a moving WSI. We estimate a dense backward field
\begin{equation}
    \mathbf{f}:\Omega_A\rightarrow\Omega_B,
    \label{eq:backward_mapping}
\end{equation}
where $\mathbf{f}(\mathbf{x})$ locates in $B$ the correspondence of $\mathbf{x}\in\Omega_A$, giving $B_{\mathrm{warp}}(\mathbf{x})=B(\mathbf{f}(\mathbf{x}))$. Matching uses normalized coordinates, which are mapped back to native WSI coordinates.
\par\endgroup

The same formulation covers adjacent, differently stained, and serial sections without stain labels or task-specific heads. PathoAlign builds on RoMa's coarse-to-fine architecture~\cite{edstedt2024roma}: frozen DINOv2 features~\cite{oquab2024dinov2} drive a global matching (GM) decoder, followed by VGG-based residual refiners~\cite{simonyan2015vgg}. Fig.~\ref{fig:pipeline} summarizes the training and inference pipeline. Synthetic pathology pairs with known transformations train the matching and refinement decoders using dense correspondence and localization-quality-aware certainty supervision. At inference, we propose a multi-resolution coarse correspondence fusion method. First, the oriented WSI pair is resized to four full-field resolutions and processed by the same checkpoint. Second, predicted certainty and forward-backward consistency guide automatic fusion of the coarse correspondences, followed by shared local refinement and warping in native WSI coordinates. 
\label{sec:pathology_adaptation}

We construct synthetic pairs from public pathology images to model stain variation, repetitive morphology, deformation, and partial tissue correspondence. From an image $X$, two appearance transforms and a known mapping $T$ form $(X_A,X_B)$. We apply two types of transformations: geometric and photometric augmentation. Geometry combines global, perspective, crop--resize, and smooth nonrigid transforms. Photometric augmentation covers stain, color, blur, noise, compression, and channel variation. Known $T$ yields dense ground truth $\mathbf{g}(\mathbf{x})$. White defects simulate missing tissue, and $m(\mathbf{x})\in\{0,1\}$ masks out-of-bounds points and defects in either view. Pairs are synthesized at $864^2$ and jointly resized with their field and mask to $560^2$.

Following RoMa~\cite{edstedt2024roma}, we train the GM and refinement decoders while freezing both encoders. At scale $s\in\{16,8,4,2,1\}$, the robust regression loss uses
\begin{equation}
    e_s(\mathbf{x})=\lVert\mathbf{f}_s(\mathbf{x})-\mathbf{g}_s(\mathbf{x})\rVert_2,
    \qquad
    \rho_s(e)=c_s^{\alpha}\left[\left(\frac{e}{c_s}\right)^2+1\right]^{\alpha/2},
    \label{eq:robust_regression}
\end{equation}
where $c_s=10^{-4}s$ and $\alpha=0.5$. Cross-entropy supervises the GM coordinate lattice, and Eq.~\eqref{eq:robust_regression} supervises valid refinement locations. Correspondences are detached between scales so each refiner corrects the propagated estimate locally.

\subsubsection{Localization-quality-aware certainty supervision.}
The original binary validity in RoMa cannot distinguish an accurate match from a poorly localized in-bounds prediction. We instead train certainty with a soft target combining validity and localization quality.

For a prediction at scale $s$, we convert normalized endpoint error to pixels of the $H\times W$ training image,
\begin{equation}
    E^{\mathrm{px}}_s(\mathbf{x})=
    \sqrt{
        \left[\frac{W}{2}\left(f^x_s-g^x_s\right)\right]^2+
        \left[\frac{H}{2}\left(f^y_s-g^y_s\right)\right]^2+\epsilon
    }.
    \label{eq:pixel_epe}
\end{equation}
Here, $\epsilon=10^{-8}$ is a small positive constant added inside the square root for numerical stability near zero endpoint error.
% Implementation: cvpr_preexperiments/code/romatch/losses/direct_synthetic_loss.py,
% DirectSyntheticRobustLosses.certainty_target_from_prediction, eps=1e-8.
The certainty target is
\begin{equation}
    q_s(\mathbf{x})=
    \operatorname{stopgrad}\!\left[
        m_s(\mathbf{x})
        \exp\!\left(-\frac{E^{\mathrm{px}}_s(\mathbf{x})}{\tau_s}\right)
    \right],
    \qquad \tau_s=4s,
    \label{eq:quality_certainty}
\end{equation}
where $m_s$ is the scale-specific validity mask and also excludes points beyond a refiner's reachable neighborhood. The stop-gradient prevents the geometry predictor from reducing its target instead of its error. We apply $\operatorname{BCEWithLogits}(z_s,q_s)$ to GM and refinement certainty logits. The full objective is
\begin{equation}
    \begin{aligned}
    \mathcal{L}={}&\mathcal{L}_{\mathrm{GM,cls}}
    +\lambda_c\mathcal{L}_{\mathrm{GM,cert}}\\
    &+\sum_{s\in\{16,8,4,2,1\}}
    \left(\mathcal{L}^{s}_{\mathrm{reg}}+
    \lambda_c\mathcal{L}^{s}_{\mathrm{cert}}\right).
    \end{aligned}
    \label{eq:training_objective}
\end{equation}
We use $\lambda_c=0.01$. Certainty is a localization-quality signal.

\begin{figure}[!t]
    \centering
    \includegraphics[width=0.90\columnwidth]{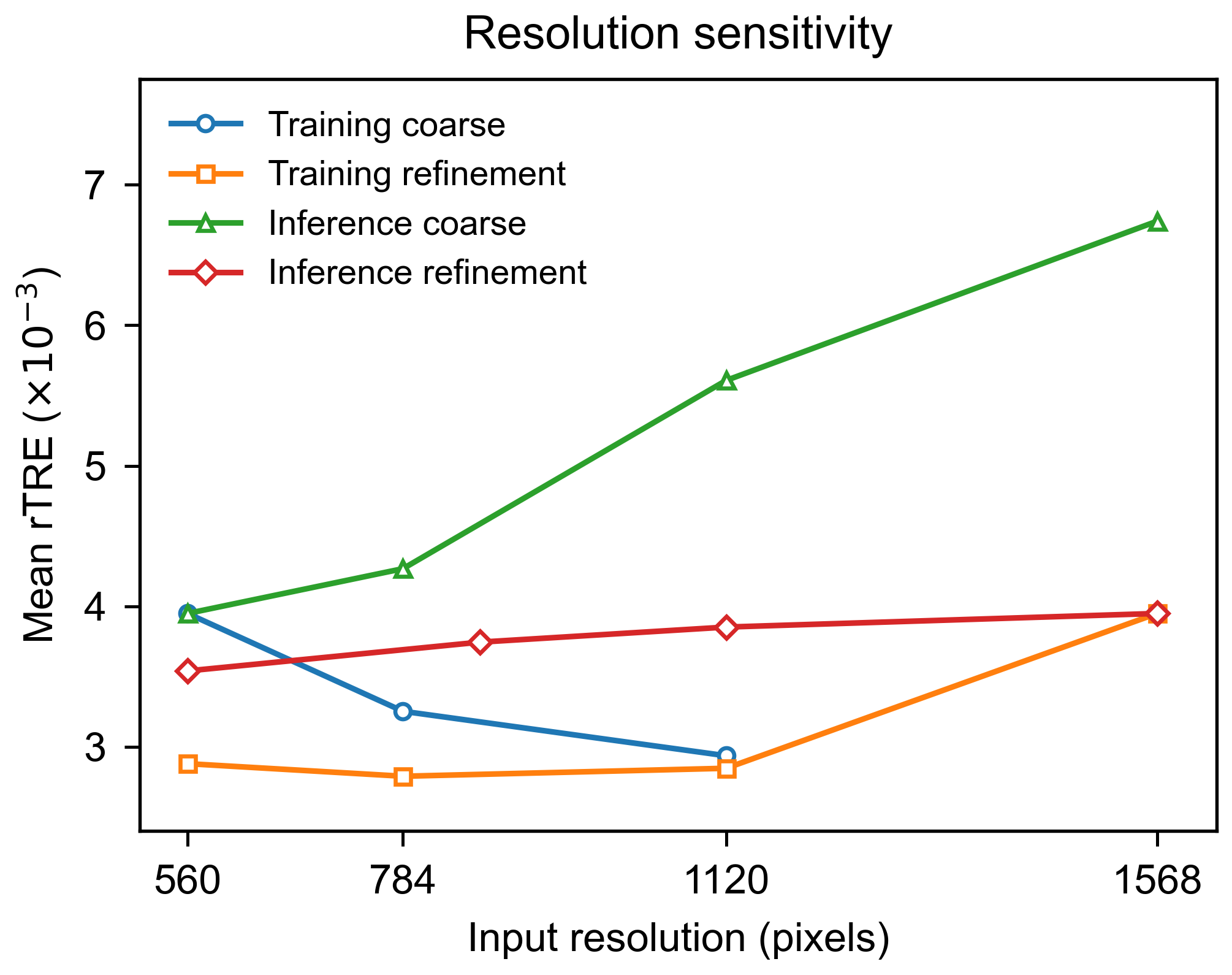}
    \caption{Inference coarse resolution produces the largest variation in registration error over the displayed ANHIR resolution sweeps. The blue training-coarse curve omits 1568 pixels because training at higher coarse resolutions incurs substantial computational cost and exceeded our available compute budget.}
    \label{fig:resolution_sensitivity}
\end{figure}

\subsection{Multi-Resolution Correspondence Fusion}
RoMa uses a single input resolution per stage, but no single coarse resolution suits all gigapixel WSI pairs. Our ANHIR study (Fig.~\ref{fig:resolution_sensitivity}) shows that inference coarse resolution has the largest effect on mean rTRE over the tested ranges, while higher refinement resolution offers no improvement. We fix coarse resolution at $560\times560$ when varying refinement, and refinement at $1568\times1568$ when varying coarse resolution. Coarse errors constrain subsequent local refinement, and the best resolution varies across pairs (Fig.~\ref{fig:multiscale_visualization}). These findings motivate inference-time multi-resolution fusion without the cost of higher-resolution training.

\label{sec:resolution_adaptive}
\paragraph{Multi-resolution coarse-correspondence generation.}
We preserve the full tissue field of view and resize each oriented WSI pair to
\begin{equation}
    \mathcal{R}=\{280,560,784,1120\}.
\end{equation}
For each $r$, the encoder and adapted GM decoder predict forward field $\mathbf{f}_r:A\rightarrow B$, certainty $p_r$, and, after swapping inputs, an independently predicted reverse field $\mathbf{b}_r:B\rightarrow A$. Here, $p_r(\mathbf{x})\in[0,1]$ is the predicted certainty of the correspondence at $\mathbf{x}$ for input resolution $r$.

The four query grids contain $20^2$, $40^2$, $56^2$, and $80^2$ locations. Forward fields and probabilities are bilinearly aligned to the $40^2$ grid of the $r_0=560$ reference. All views share the same field of view and normalized search coordinates. Reverse fields remain native and are sampled at forward predictions.

For a reference-grid point $\mathbf{x}$, the forward-backward cycle error and candidate score are
\begin{equation}
    \begin{aligned}
    e_r(\mathbf{x})={}&
    \left\lVert\mathbf{b}_r\!\left(\mathbf{f}_r(\mathbf{x})\right)-\mathbf{x}\right\rVert_2,
    \\
    S_r(\mathbf{x})={}&e_r(\mathbf{x})+
    \beta\left[1-p_r(\mathbf{x})\right],
    \quad \beta=0.03.
    \end{aligned}
    \label{eq:candidate_score}
\end{equation}
Invalid predictions are excluded, and $r^*(\mathbf{x})=\arg\min_r S_r(\mathbf{x})$ denotes the candidate resolution with the lowest score at $\mathbf{x}$. This resolution varies spatially and may equal the 560-pixel reference.

\paragraph{Reference-anchored automatic fusion.}
Fusion combines predicted certainty and forward-backward consistency without correspondence labels during inference. Because cycle consistency may favor a self-consistent error, a candidate modifies the 560 reference only when
\begin{equation}
    e_{r^*}(\mathbf{x})+\delta
    <\eta e_{560}(\mathbf{x}),
    \qquad
    p_{r^*}(\mathbf{x})\geq\gamma p_{560}(\mathbf{x}),
    \label{eq:acceptance_guard}
\end{equation}
Here, $\delta=0.01$ is the cycle-error margin in normalized coordinates, $\eta=0.5$ is the required cycle-error ratio, and $\gamma=0.5$ is the minimum certainty ratio relative to the reference. These thresholds impose a conservative gate: the candidate must reduce cycle error by more than half with an additional $0.01$ margin, while retaining at least half the reference certainty. They are inherited from cycle-guard and fixed within the adopted small-residual blending policy, which achieved the lowest pooled mean rTRE among four fully evaluated configurations in exploratory ANHIR comparisons, rather than representing an independently optimized threshold combination. Otherwise, the reference is retained. Rejected candidates are not replaced by the next-ranked scale.
% Provenance: configs/pathoroma_locked_smallblend_20261111.json;
% outputs/cycle_gate_search_20261112/analysis/selected_candidate.json.
% The later sweep selected margin=0.04 but explicitly did not promote it.

For moving-image width $W_B$, height $H_B$, and diagonal $D_B$, candidate-reference deviation is
\begin{equation}
    d(\mathbf{x})=
    \frac{1}{D_B}
    \sqrt{
      \left[\frac{W_B}{2}\left(f^x_{r^*}-f^x_{560}\right)\right]^2+
      \left[\frac{H_B}{2}\left(f^y_{r^*}-f^y_{560}\right)\right]^2
    }.
    \label{eq:prediction_distance}
\end{equation}
Accepted small residuals are blended, while larger corrections replace the reference:
\begin{equation}
    \lambda(\mathbf{x})=
    \begin{cases}
        0, & \text{candidate rejected},\\
        0.5, & \text{candidate accepted and }d(\mathbf{x})\leq0.01,\\
        1, & \text{candidate accepted and }d(\mathbf{x})>0.01.
    \end{cases}
    \label{eq:blend_weight}
\end{equation}
The fused correspondence and probability are
\begin{equation}
    \widetilde{\mathbf{f}}=(1-\lambda)\mathbf{f}_{560}+\lambda\mathbf{f}_{r^*},
    \qquad
    \widetilde{p}=(1-\lambda)p_{560}+\lambda p_{r^*}.
    \label{eq:fused_coarse}
\end{equation}
We blend coordinates and probabilities, convert $\widetilde{p}$ back to a logit, and initialize the original refinement decoder. A shared refinement path processes the $560\times560$ input through feature strides of 16, 8, 4, 2, and 1. Additional VGG-only refinement uses an input resolution of $1568\times1568$ pixels and feature strides of 8, 4, 2, and 1. We average neither features nor fine outputs. The final normalized field is mapped to native WSI coordinates and orientation is inverted.

\section{Dataset}
\label{sec:dataset}

We use public pathology images for synthetic training and evaluate registration on ANHIR, HyReCo, and an in-house serial mouse retinal-section benchmark.

\subsection{Data collection and cleaning}
\label{sec:data_collection}

Training uses ADPv2 Part I~\cite{yang2026adpv2} and UniToPatho~\cite{barbano2021unitopatho}, comprising 10,886 and 5,960 unique images, respectively. Repeating UniToPatho paths for source balancing yields 22,806 manifest entries from 16,846 unique images, not distinct WSIs. Known synthetic transformations provide dense correspondence targets. A WSI-disjoint internal validation set contains 1,424 images, and 2,399 UniToPatho official test images remain excluded from training. The internal validation set was not used for epoch-wise checkpoint selection. We evaluate a fixed update-5,000 checkpoint.

ANHIR~\cite{borovec2020anhir} supplies 222 evaluation pairs with 19,967 landmark correspondences across heterogeneous stains and tissue structures. HyReCo~\cite{lotz2023hyreco} contributes 27 H\&E-to-other-stain pairs with 428 correspondences. Our Retina dataset contains 12 consecutive H\&E-stained coronal WSIs from one mouse retina, forming 11 ordered adjacent-section pairs. We will make the slides, annotations, and evaluation protocol public for pairwise registration and future three-dimensional reconstruction studies.

% TODO before submission: add animal protocol/ethics approval, section thickness,
% scanner model, scanning magnification or microns-per-pixel, and exact release URL.

\subsection{Data Annotation}
\label{sec:data_annotation}

ANHIR and HyReCo use their provided landmarks. For Retina, domain experts annotate corresponding anatomical locations in full-resolution QuPath views~\cite{bankhead2017qupath}, using local morphology and surrounding context. The 338 annotated landmark instances yield 228 pairwise correspondences across the 11 adjacent pairs. All shared landmarks enter evaluation without performance-based selection. 

% Keep Table 1 and Figure 4 together; place robustness/runtime below Figure 5 and ablations below Figure 6.
\begin{figure*}[t]
\begingroup
\centering
\captionsetup[table]{labelfont=normalfont,textfont=normalfont}
\captionof{table}{Quantitative performance comparison with existing methods on three WSI registration benchmarks. ANHIR uses 189 common-success pairs (17,240 landmarks). TRE and RMSE are in native moving-slide pixels. Relative metrics are scaled by $10^3$.}
\label{tab:quantitative_main}
\footnotesize
\setlength{\tabcolsep}{3pt}
\renewcommand{\arraystretch}{1.08}
\setlength{\aboverulesep}{1.2pt}
\setlength{\belowrulesep}{1.2pt}
\begin{tabular}{llrrrrrrr}
\toprule
Dataset & Method & Mean $\downarrow$ & Med. $\downarrow$ & P95 $\downarrow$ & rMean $\downarrow$ & rMed. $\downarrow$ & rP95 $\downarrow$ & RMSE $\downarrow$ \\
\midrule
ANHIR & DeeperHistReg~\cite{wodzinski2024deeperhistreg} & 61.309 & 21.202 & 181.072 & 4.939 & 1.615 & 15.138 & 201.554 \\
& VALIS~\cite{gatenbee2023valis} & 1308.785 & 43.390 & 6092.552 & 106.888 & 3.247 & 492.730 & 2777.047 \\
& LDDMM$^\dagger$~\cite{beg2005lddmm,thirion1998demons} & 738.147 & 95.607 & 4776.787 & 53.921 & 7.572 & 352.280 & 1979.239 \\
\cmidrule(lr){2-9}
& PathoAlign(ours) & \textbf{33.508} & \textbf{15.368} & \textbf{115.564} & \textbf{2.617} & \textbf{1.161} & \textbf{9.497} & \textbf{79.556} \\
\midrule
HyReCo & DeeperHistReg~\cite{wodzinski2024deeperhistreg} & 273.645 & 33.001 & 1423.574 & 1.146 & 0.137 & 5.901 & 748.616 \\
& VALIS~\cite{gatenbee2023valis} & 86.208 & 29.151 & 199.599 & 0.359 & 0.121 & 0.831 & 355.816 \\
& LDDMM$^\dagger$~\cite{beg2005lddmm,thirion1998demons} & 1740.187 & 148.059 & 3942.688 & 7.297 & 0.616 & 16.532 & 6308.969 \\
\cmidrule(lr){2-9}
& PathoAlign(ours) & \textbf{78.890} & \textbf{27.807} & \textbf{192.253} & \textbf{0.329} & \textbf{0.116} & \textbf{0.800} & \textbf{342.424} \\
\midrule
Retina & DeeperHistReg~\cite{wodzinski2024deeperhistreg} & 426.477 & 51.117 & 2473.801 & 18.861 & 2.298 & 105.558 & 989.713 \\
& VALIS~\cite{gatenbee2023valis} & 73.879 & 26.817 & 228.378 & 3.433 & 1.187 & 11.226 & 157.752 \\
& LDDMM$^\dagger$~\cite{beg2005lddmm,thirion1998demons} & 154.980 & 121.998 & 391.550 & 7.221 & 5.377 & 19.384 & 213.979 \\
\cmidrule(lr){2-9}
& PathoAlign(ours) & \textbf{51.578} & \textbf{20.226} & \textbf{188.417} & \textbf{2.398} & \textbf{0.922} & \textbf{8.551} & \textbf{129.836} \\
\bottomrule
\end{tabular}
\par
\endgroup
\par\vspace{8pt}
\centering
    \includegraphics[width=0.90\textwidth]{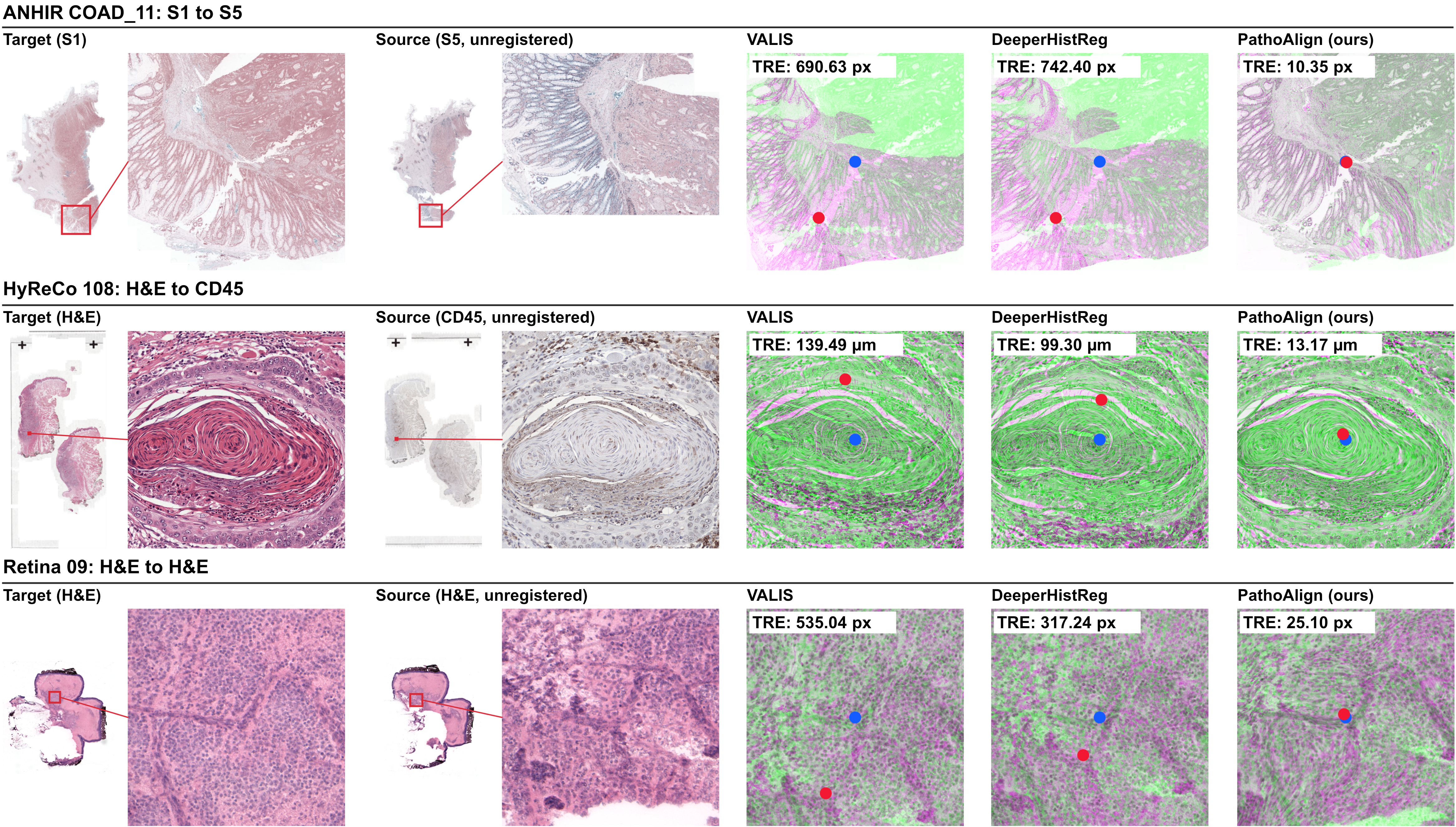}
    \captionsetup{labelfont=normalfont}
    \captionof{figure}{\textbf{Qualitative comparison of WSI registration methods.} Green--magenta overlays and paired landmarks visualize the registration performance of PathoAlign and two existing WSI registration methods, highlighting the improved landmark correspondence accuracy and reduced local displacement achieved by PathoAlign.}
    \label{fig:qualitative_method_comparison}
\end{figure*}

\begin{figure*}[t]
\centering
    \includegraphics[width=\textwidth]{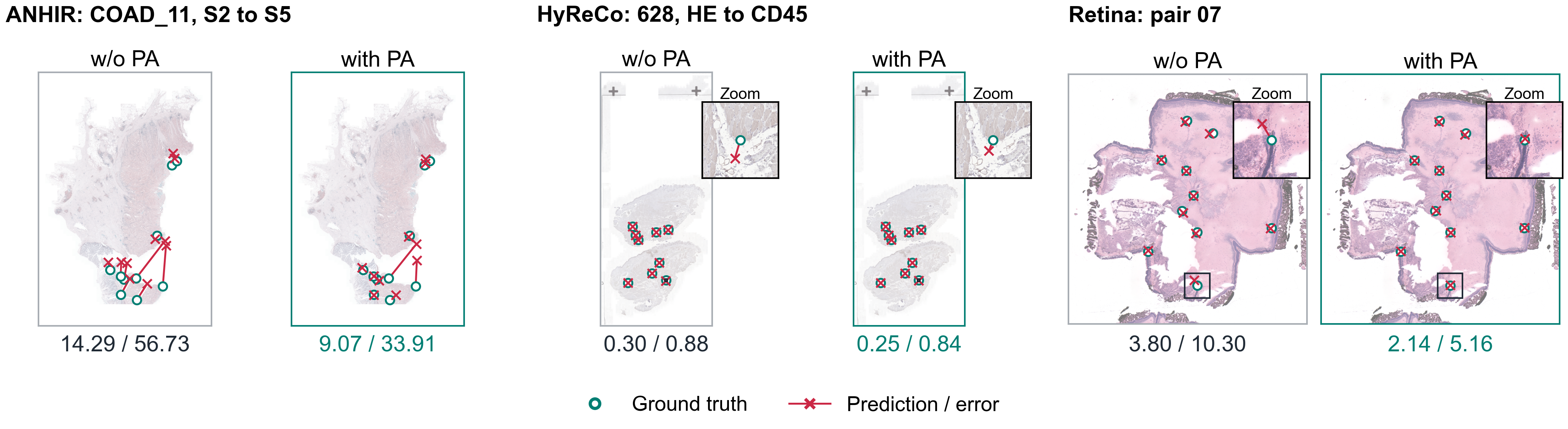}
    \captionsetup{labelfont=normalfont}
    \caption{\textbf{Qualitative ablation study of pathology adaptation (PA).} Correspondence visualizations with and without PA on three representative WSI pairs, one selected from each dataset, illustrating the effect of pathology adaptation on dense matching.}
    \label{fig:pathology_ft}
\par\vspace{6pt}
\begin{minipage}[t]{\columnwidth}
\centering
\captionsetup[table]{labelfont=normalfont,textfont=normalfont}
\captionof{table}{Failure-aware robustness comparison on three datasets.}
\label{tab:robustness_nauc}
\footnotesize
\setlength{\tabcolsep}{4pt}
\renewcommand{\arraystretch}{1.08}
\setlength{\aboverulesep}{1pt}
\setlength{\belowrulesep}{1pt}
\begin{tabular}{lrrr}
\toprule
Method & ANHIR & HyReCo & Retina \\
\midrule
DeeperHistReg & 67.18 & 90.05 & 57.01 \\
VALIS & 41.93 & 96.83 & 73.34 \\
LDDMM$^\dagger$ & 33.65 & 71.43 & 42.44 \\
\midrule
PathoAlign(ours) & \textbf{76.70} & \textbf{97.14} & \textbf{80.02} \\
\bottomrule
\end{tabular}

\end{minipage}\hfill
\begin{minipage}[t]{\columnwidth}
\centering
\captionsetup[table]{labelfont=normalfont,textfont=normalfont}
\captionof{table}{Runtime comparison on three datasets. Mean recorded runtime per common-success pair (s, $\downarrow$).}
\label{tab:runtime}
\footnotesize
\setlength{\tabcolsep}{4pt}
\renewcommand{\arraystretch}{1.08}
\setlength{\aboverulesep}{1pt}
\setlength{\belowrulesep}{1pt}
\begin{tabular}{lrrr}
\toprule
Method & ANHIR & HyReCo & Retina \\
\midrule
DeeperHistReg & 44.84 & 34.14 & 46.12 \\
VALIS & 294.38 & 190.06 & 312.25 \\
LDDMM$^\dagger$ & 185.77 & 132.41 & 274.83 \\
\midrule
PathoAlign(ours) & \textbf{4.45} & \textbf{2.61} & \textbf{11.13} \\
\bottomrule
\end{tabular}

\end{minipage}
\end{figure*}

\begin{figure*}[t]
    \centering
    \includegraphics[width=\textwidth]{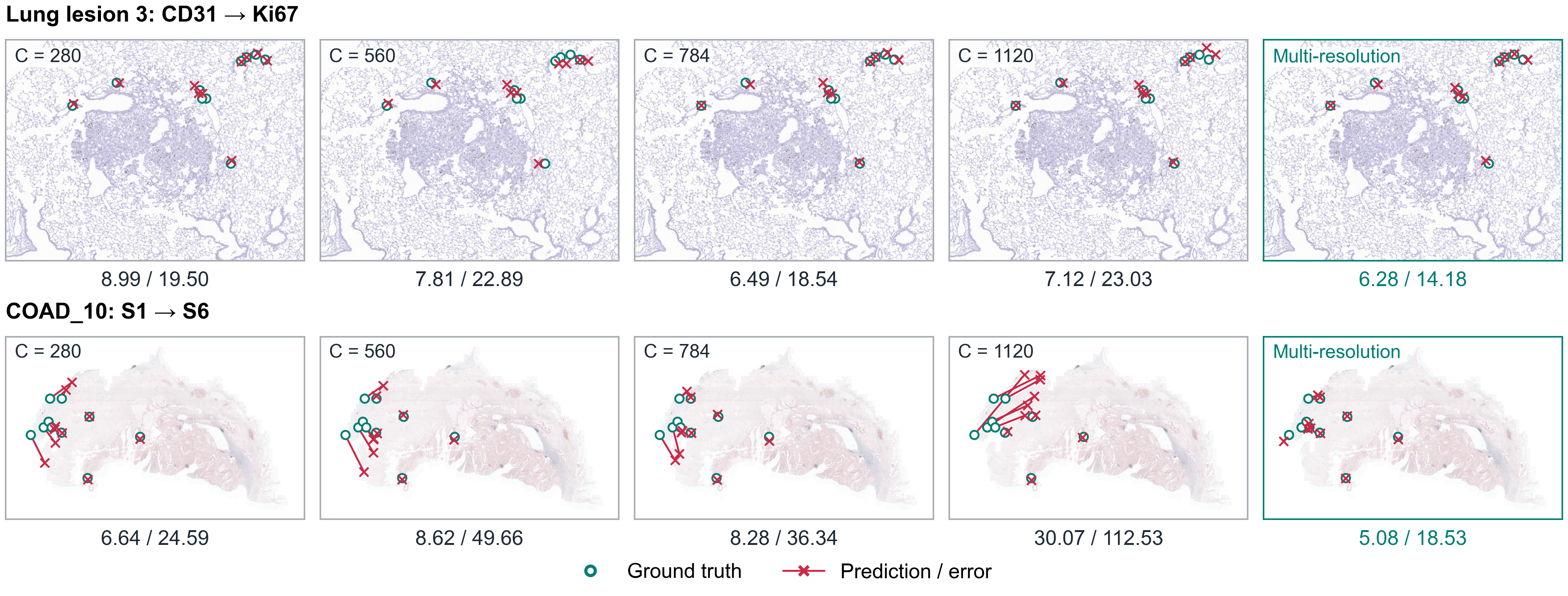}
    \captionsetup{labelfont=normalfont}
    \caption{\textbf{Qualitative ablation study of multi-resolution correspondence fusion.} Visual comparisons of dense correspondence predictions with and without multi-resolution fusion across representative WSI pairs. The corresponding pair-level Mean/P95 normalized TRE values are reported for quantitative comparison ($\times10^3$).}
    \label{fig:multiscale_visualization}
\par\vspace{6pt}
\begin{minipage}[t]{\columnwidth}
\centering
\captionsetup[table]{labelfont=normalfont,textfont=normalfont}
\captionof{table}{Ablation study on pathology adaptation (PA). Pretrained RoMa is compared with PA. rMean is scaled by $10^3$.}
\label{tab:pathology_ft}
\footnotesize
\setlength{\tabcolsep}{3pt}
\renewcommand{\arraystretch}{1.08}
\setlength{\aboverulesep}{1pt}
\setlength{\belowrulesep}{1pt}
\begin{tabular}{lcrrrr}
\toprule
Dataset & PA & Mean $\downarrow$ & Med. $\downarrow$ & P95 $\downarrow$ & rMean $\downarrow$ \\
\midrule
ANHIR & $\times$ & 39.581 & 20.763 & 133.289 & 3.118 \\
\cmidrule(lr){2-6}
& $\checkmark$ & \textbf{36.251} & \textbf{16.324} & \textbf{127.820} & \textbf{2.843} \\
\midrule
HyReCo & $\times$ & 82.171 & 34.446 & 194.658 & 0.342 \\
\cmidrule(lr){2-6}
& $\checkmark$ & \textbf{78.894} & \textbf{27.053} & \textbf{192.591} & \textbf{0.329} \\
\midrule
Retina & $\times$ & 63.472 & 26.078 & 224.873 & 2.928 \\
\cmidrule(lr){2-6}
& $\checkmark$ & \textbf{51.593} & \textbf{20.527} & \textbf{187.877} & \textbf{2.399} \\
\bottomrule
\end{tabular}

\end{minipage}\hfill
\begin{minipage}[t]{\columnwidth}
\centering
\captionsetup[table]{labelfont=normalfont,textfont=normalfont}
\captionof{table}{Ablation study on quality-aware supervision (QA) and multi-resolution correspondence fusion (MS). Evaluated on all 222 ANHIR pairs (19,967 landmarks).}
\label{tab:ablation_anhir}
\footnotesize
\setlength{\tabcolsep}{4pt}
\renewcommand{\arraystretch}{1.08}
\setlength{\aboverulesep}{1pt}
\setlength{\belowrulesep}{1pt}
\begin{tabular}{ccrrrr}
\toprule
QA & MS & Mean $\downarrow$ & P99 $\downarrow$ & RMSE $\downarrow$ & Tail Mean$_{95}$ $\downarrow$ \\
\midrule
$\times$ & $\times$ & 36.251 & 302.822 & 84.531 & 260.955 \\
$\checkmark$ & $\times$ & 36.287 & 303.609 & 84.875 & 261.796 \\
$\times$ & $\checkmark$ & 36.091 & 301.433 & 82.601 & 256.672 \\
\midrule
$\checkmark$ & $\checkmark$ & \textbf{36.007} & \textbf{299.023} & \textbf{81.649} & \textbf{255.021} \\
\bottomrule
\end{tabular}
\end{minipage}

\end{figure*}

\section{Experiments and Results}
\label{sec:experiments}

% ============================================================
% 5.1 Implementation Details
% ============================================================
\subsection{Implementation Details}
\label{sec:implementation}

PathoAlign is initialized from the official RoMa outdoor checkpoint with DINOv2 ViT-L/14~\cite{oquab2024dinov2} and VGG19-BN~\cite{simonyan2015vgg}.

\paragraph{Optimization.}
Synthetic pairs are resized from $864^2$ to $560^2$ for joint coarse--fine training. With both encoders frozen, AdamW~\cite{loshchilov2019adamw} optimizes the remaining modules for 5,000 updates, using a batch size of 2, a learning rate of $10^{-5}$, weight decay of $0.01$, seed 0, FP16 precision, and gradient clipping of $0.01$ on four 40-GB NVIDIA A100 GPUs.

\paragraph{Inference.}
The resolution sensitivity study (Fig.~\ref{fig:resolution_sensitivity}) motivates a reference coarse input resolution of $560\times560$ pixels. Alternative resolutions of 280, 784, and 1120 pixels per side contribute through reliability-gated fusion. The fused field passes through the reference refinement chain, followed by additional VGG refinement at $1568\times1568$ pixels. These resolutions and the checkpoint obtained after 5,000 updates are fixed across datasets, without test-time training.

\paragraph{Metrics.}
For a correspondence $(\mathbf{x}_i,\mathbf{y}_i)$ and fixed-to-moving mapping $\hat{\phi}$, the target registration error (TRE) is defined as
\begin{equation}
    \mathrm{TRE}_i =
    \left\|\hat{\phi}(\mathbf{x}_i)-\mathbf{y}_i\right\|_2,
\end{equation}
measured in native moving-slide pixels. We report pooled landmark-level mean, median, 95th percentile (P95), and root mean squared error (RMSE), rather than averages of pair-level summaries.

Relative TRE is defined as $\mathrm{rTRE}_i=\mathrm{TRE}_i/d_m$, where $d_m$ is the moving-image diagonal. Its summary statistics are scaled by $10^3$. Lower TRE and rTRE indicate better registration accuracy. HyReCo pixel spacing permits conversion of TRE into micrometers.

We additionally report nAUC@.01, defined as the mean of $\max(1-\mathrm{rTRE}_i/0.01,0)$ over all expected landmarks, assigning zero to program failures. Values are expressed as percentages, with higher values indicating better performance. Ablation studies additionally report P99 and Tail Mean$_{95}$, defined as the mean error at or above P95. Runtime is measured as the mean wall-clock time in seconds per common-success pair.

\paragraph{Baselines.}
We compare our method against several representative WSI registration methods with publicly available implementations, including DeeperHistReg~\cite{wodzinski2024deeperhistreg}, VALIS~\cite{gatenbee2023valis}, and LDDMM$^\dagger$~\cite{beg2005lddmm}. DeeperHistReg uses a 4096-pixel working limit, while VALIS uses 512 pixels for initialization and 4096 pixels for subsequent processing. LDDMM$^\dagger$ denotes the archived configuration of affine initialization followed by SimpleITK Diffeomorphic Demons~\cite{thirion1998demons,lowekamp2013simpleitk}, with pyramid factors of 4, 2, and 1 and 80 nonrigid iterations. All methods use identical image pairs and landmarks, image-only orientation handling, and no landmark-based tuning.

% ============================================================
% 5.2 Main Results
% ============================================================
\subsection{Main Results}
\label{sec:main_results}

\paragraph{Quantitative comparisons.}
As shown in Table~\ref{tab:quantitative_main}, PathoAlign achieves the lowest mean, median, and P95 errors in both TRE and rTRE across all three datasets. On ANHIR, PathoAlign reduces the mean TRE to 33.508 pixels, compared with 61.309 pixels obtained by DeeperHistReg. On HyReCo, it achieves a mean TRE of 78.890 pixels, outperforming VALIS (86.208 pixels), with corresponding mean, median, and P95 errors of 19.17, 6.76, and 46.72~$\mu$m, respectively. On the Retina dataset, PathoAlign further reduces the mean TRE to 51.578 pixels, compared with 73.879 pixels obtained by VALIS. These consistent improvements across heterogeneous stains, adjacent sections, and serial tissue sections demonstrate the effectiveness of PathoAlign in handling diverse WSI registration scenarios. By establishing dense correspondences throughout the tissue, PathoAlign provides more comprehensive spatial constraints than methods relying on sparse landmarks or localized region correspondences.

\paragraph{Qualitative results.}
Fig.~\ref{fig:qualitative_method_comparison} presents local tissue crops with paired landmarks and green--magenta overlays for three representative WSI pairs. The corresponding local TRE values are 10.35 pixels on ANHIR, 13.17~$\mu$m on HyReCo, and 25.10 pixels on Retina. Compared with VALIS and DeeperHistReg, PathoAlign produces closer landmark coincidence and more consistent structural overlap, particularly around complex tissue structures. These visual comparisons further support the quantitative results, demonstrating that dense correspondence predictions provide more precise spatial constraints for fine-level tissue alignment.

\paragraph{Failure-aware robustness.}
PathoAlign has the highest nAUC across datasets (Table~\ref{tab:robustness_nauc}), completing all 222 ANHIR pairs versus 216 for DeeperHistReg and LDDMM$^\dagger$ and 189 for VALIS. All methods complete HyReCo and Retina. Retina results are descriptive, as sections come from one specimen.

ANHIR failures stem from PIL loading limits or abnormal exits, not error-based exclusion. TRE and rTRE use common-success subsets, while nAUC retains all pairs with zero assigned to failures.

\paragraph{Runtime efficiency.}
As reported in Table~\ref{tab:runtime}, PathoAlign achieves the shortest recorded runtime across all three datasets under the GPU-accelerated evaluation setup, requiring an average of 4.45, 2.61, and 11.13 seconds per common-success pair on ANHIR, HyReCo, and Retina, respectively. These results demonstrate that PathoAlign maintains computational efficiency alongside its improved registration accuracy. However, hardware and concurrent computational loads also differ across methods. Therefore, these measurements reflect the recorded runtime under the adopted evaluation setup rather than a controlled end-to-end speed comparison.

% ============================================================
% 5.3 Ablation Study
% ============================================================
\subsection{Ablation Study}
\label{sec:ablation}

\paragraph{Pathology adaptation (PA).}
We first investigate the effect of pathology adaptation by comparing the pretrained RoMa model with its pathology-adapted counterpart, as reported in Table~\ref{tab:pathology_ft}. Both disable quality-aware supervision (QA) and multi-resolution correspondence fusion (MS), and use unidirectional prediction with identical image-only orientations. The pathology-adapted configuration achieves lower errors across all reported metrics and datasets. For example, the mean TRE decreases from 39.581 to 36.251 pixels on ANHIR, from 82.171 to 78.894 pixels on HyReCo, and from 63.472 to 51.593 pixels on Retina. These results indicate improved registration performance after pathology adaptation.

Fig.~\ref{fig:pathology_ft} provides qualitative comparisons of correspondence predictions with and without PA on representative WSI pairs from the three datasets. The displayed examples show improved landmark localization and reduced registration errors after adaptation. Each dataset is represented by the pair with the largest mean TRE reduction, together with up to ten of the most-improved landmarks. The reported mean and P95 values are computed using all landmarks in each pair. The refinement resolution is $1568\times1568$ pixels for both configurations on ANHIR and Retina, while the HyReCo visualization follows the settings in Table~\ref{tab:pathology_ft}.

\paragraph{Multi-resolution correspondence fusion (MS).}
We further examine the contributions of QA and MS on ANHIR, as summarized in Table~\ref{tab:ablation_anhir}. All four variants include pathology adaptation and use joint coarse--fine training at $560\times560$ pixels, with inference refinement at $1568\times1568$ pixels. When enabled, MS combines coarse predictions from four input resolutions: 280, 560, 784, and 1120 pixels per side. QA alone slightly degrades all four reported metrics, whereas combining QA with MS improves the results over MS alone and achieves the best overall performance, with a mean error of 36.007, P99 of 299.023, RMSE of 81.649, and Tail Mean$_{95}$ of 255.021. These relatively small differences suggest that QA and MS provide complementary benefits in this experiment, rather than establishing a general synergistic mechanism.

Fig.~\ref{fig:multiscale_visualization} further visualizes the effect of multi-resolution correspondence fusion. All configurations use the same checkpoint and a refinement resolution of $1568\times1568$ pixels. The reported mean and P95 values are computed over all landmarks in each pair. The failure observed in the COAD example at a coarse resolution of $1120\times1120$ pixels further illustrates that increasing resolution does not uniformly improve matching. Instead, unreliable predictions must be identified and filtered during cross-resolution fusion.

\section{Conclusion}
\label{sec:conclusion}

We present PathoAlign, the first pathology-adatped dense matching model for WSI registration to incorporate multi-resolution correspondence fusion.
By training on large-scale synthetic WSI pairs, PathoAlign adapts dense feature matching to the appearance and geometric variations of histopathology images.
Additionally, coarse errors constrain subsequent local refinement, and the best resolution varies across WSI pairs. These findings motivate our multi-resolution fusion at the coarse correspondence level.
Experiments on public benchmarks and an expert-annotated serial-section mouse retinal dataset demonstrate state-of-the-art registration accuracy, highlighting its potential to support cross-section integration, computational pathology, and spatial omics-related biological studies.

\paragraph{Limitations.}
PathoAlign's fast inference relies on GPU acceleration, limiting its deployment where GPU resources are unavailable. The gains from multi-resolution fusion remain modest. More real-world evaluation data are needed to establish the extent of these gains, and slight degradation on some already well-registered pairs offsets improvements on difficult pairs. More robust fusion should preserve accurate alignments while substantially improving difficult cases.

% Keep queued manuscript floats out of the reference list.
\clearpage
\section*{LLM Usage Statement}
We used ChatGPT (OpenAI) to assist with grammar correction and language polishing of the manuscript, as well as coding-related tasks. All AI-assisted suggestions and code were reviewed and verified by the authors, who take full responsibility for the final manuscript, code, and research results.

{
    \small
    \bibliographystyle{ieeenat_fullname}
    \bibliography{main,pathoroma_refs}
}


\end{document}